\documentclass[letterpaper,10pt,conference]{ieeeconf}

\IEEEoverridecommandlockouts
\usepackage{amsmath,amssymb,mathtools,bm}
\usepackage{graphicx}
\usepackage{booktabs}
\usepackage{multirow}
\usepackage{xcolor}
\usepackage{microtype}
\usepackage{url}
\usepackage{cite}
\usepackage{subcaption}
\usepackage{tikz}
\usetikzlibrary{arrows.meta,positioning,fit,calc,backgrounds}

\usepackage{siunitx}
\usepackage{makecell}
\newtheorem{theorem}{Theorem}
\newtheorem{proposition}{Proposition}
\newtheorem{corollary}{Corollary}
\newtheorem{lemma}{Lemma}

\newtheorem{definition}{Definition}

\newcommand{\R}{\mathbb{R}}

\newcommand{\E}{\mathbb{E}}

\newcommand{\M}{\mathcal{M}}
\newcommand{\Mphi}{\mathcal{M}_{\phi}}
\newcommand{\Sphi}{S_{\phi}}
\newcommand{\rstar}{r^{\star}}

\newcommand{\piphi}{\pi_{\phi}^{\star}}
\newcommand{\rphi}{r_{\phi}}
\newcommand{\rbar}{\bar r}
\newcommand{\rhat}{\hat r}

\newcommand{\ubar}{\bar u}

\newcommand{\lift}{\mathrm{lift}}
\newcommand{\EC}{\mathrm{EC}}

\newcommand{\spann}{\mathrm{span}}

\newcommand{\Reg}{\mathrm{SubOpt}}

\newcommand{\epsR}{\epsilon_R}
\newcommand{\epsP}{\epsilon_P}

\newcommand{\Done}{D_1}
\newcommand{\Dtwo}{D_2}
\newcommand{\Dthree}{D_3}
\newcommand{\Dfour}{D_4}

\newcommand{\Phig}{\Phi}
\newcommand{\Phib}{\bar\Phi}

\newcommand{\pil}{\pi_{\rm{lift}}}

\newcommand{\norm}[1]{\left\lVert #1 \right\rVert}
\newcommand{\abs}[1]{\left\lvert #1 \right\rvert}
\newcommand{\inner}[2]{\left\langle #1, #2 \right\rangle}
\newcommand{\set}[1]{\left\{ #1 \right\}}

\newcommand{\rev}[1]{#1}

\allowdisplaybreaks

\newcommand{\papertitle}{Inverse Reinforcement Learning under State Abstractions}

\author{{ \centering $\text{Alperen Tercan}$}
            \hspace*{ 0.2 in}
        {\centering $\text{Mohamad Louai Shehab}$}
        \hspace*{0.2 in}
        {\centering Necmiye Ozay}
\thanks{The authors are with the University of Michigan, Ann Arbor. Emails: $\{$tercan,mlshehab,necmiye$\}$@umich.edu. This work is supported in part by ONR grant
N00014-21-1-2431 (CLEVR-AI).
}}

\title{\LARGE \bf \papertitle}

\begin{document}

\maketitle
\thispagestyle{empty}
\pagestyle{empty}

\begin{abstract}
We study inverse reinforcement learning (IRL) when the expert’s demonstrations are available only at the level of an abstract Markov decision process (MDP) obtained by state aggregation of a high-fidelity concrete MDP. This setting arises naturally when an expert operates in a low-fidelity simulator, while the goal is to recover a reward on the full concrete state space. Within the maximum-entropy IRL framework, we define the lifted abstract feasible reward set: the set of all concrete rewards obtained by lifting rewards consistent with the abstract expert policy. We then analyze the distance from the true concrete reward to this lifted set. Under exact model-irrelevance abstractions, the distance is zero; under approximate model-irrelevance, we derive explicit bounds in terms of the abstraction quality parameters. We further show how these distance bounds yield suboptimality bounds for planning with lifted abstract rewards rather than the true concrete reward. For comparison, we also establish a maximum-entropy analogue of classical abstraction suboptimality bounds. Finally, experiments on randomly generated MDPs confirm the theory and show that a minimum-span reward heuristic performs well in practice.
\end{abstract}

\section{Introduction}

Inverse reinforcement learning (IRL) seeks to recover
a reward function from observed expert behavior \cite{ng2000algorithms}. A
fundamental challenge is that IRL is inherently ill-posed:
infinitely many reward functions can explain the same
policy \cite{cao2021identifiability,ng1999policy,skalse2023invariance,kim2021reward}. To obtain meaningful solutions, structural
assumptions on the reward class are needed \cite{shehab2024learning,shehab2025efficient}.

In many practical settings, it is dangerous or costly to collect expert demonstrations in the true environment. Instead, the expert
operates in a simplified or low-fidelity simulator---one that abstracts away fine-grained state distinctions deemed irrelevant
for decision-making. For instance, a human teleoperator may
plan using a coarse spatial grid while the robot operates \rev{in a
more complex state space,} or a domain expert may demonstrate in
a computationally cheaper simulator that aggregates physically
similar configurations. The natural question is: if we recover
a reward from the abstract expert policy, how well does this
reward approximate the true concrete reward after lifting?

This question connects two bodies of literature that have
developed largely in parallel: state abstraction theory in
reinforcement learning (RL) and maximum-entropy IRL. State
abstraction, formalized through bisimulation \cite{ferns2004metrics} and model
irrelevance \cite{li2006towards,jiang2018notes}, provides conditions under which an
abstract MDP preserves relevant decision-making structure.
These conditions have been analyzed for forward RL, yielding
regret bounds for policies computed on abstract MDPs \cite{jiang2018notes,tercan2025relation}.
Existing work at the intersection of inverse reinforcement learning and abstraction has largely focused on forms of abstraction other than classical state abstraction. In particular, prior approaches have considered task or temporal abstraction through hierarchical decompositions and options \cite{krishnan2016hirl,hwang2022option}, relational or perceptual abstraction through graph-structured representations \cite{kumar2023graphirl}, and symbolic abstraction through reward-machine formalisms \cite{zhou2022srmirl}. Nevertheless, there remains relatively little work that studies classical RL-style state abstraction within IRL in a principled way, for example by explicitly analyzing what reward information is preserved, lost, or distorted under an abstraction map and how this impacts identifiability or performance after lifting back to the concrete MDP.

Our contributions are as follows. First, we introduce several distance notions to quantify the approximation loss incurred when lifting rewards from the abstract MDP back to the concrete MDP. These distances capture geometric views of the problem, distinguishing, for example, between errors associated with an entire lifted feasible family and those tied to a representative reward. We then derive explicit bounds on these distances as a function of the abstraction quality. Second, we translate these reward-space bounds into performance guarantees, bounding the regret incurred when one first learns a reward from abstract expert behavior and then lifts that reward to plan on the concrete MDP. These bounds again scale with the abstraction error. Finally, we compare this reward-lifting pipeline against direct policy lifting by establishing a maximum-entropy analogue of classical abstraction-based suboptimality bounds. Experiments on randomly generated MDPs are presented to confirm the theory.

\begin{figure}[t]
\begin{tikzpicture}[
    font=\footnotesize,
    >=Latex,
    box/.style={
        draw,
        rounded corners,
        align=center,
        minimum height=8mm,
        inner sep=3pt
    },
    lbox/.style={box, font=\small, text width=2.6cm},
    mbox/.style={box, font=\small, text width=2.6cm},
    rbox/.style={box, text width=2.8cm},
    ebox/.style={box, text width=3.8cm},
    arr/.style={->, thick},
    darr/.style={->, thick, dashed}
]

\node[font=\bfseries\small] at (-1.2,2.1) {Concrete Space};
\node[font=\bfseries\small] at (3.3,2.1) {Abstract Space};

\node[lbox, font=\small] (concretemdp) at (-1.2,1.2)
{Concrete MDP\\$M=(S,A,P,\gamma)$};

\node[ebox, font=\small] (eval) at (-1.2,-0.8)
{Evaluate on concrete MDP\\under true reward $r^\star$};

\node[lbox] (rplan) at (-1.2,-2.05)
{Replan on $M$\\to obtain $\pi^\star_{\hat r}$};

\node[lbox] (rlift) at (-1.2,-3.4)
{Lift reward\\$\hat r=\lift(\bar r)$};

\node[font=\footnotesize] (rstar) at (-1.2,0.55)
{unknown true reward $r^\star$};
\draw[darr] (rstar) -- (eval);

\draw[gray!55, dashed, line width=1.8pt] (1.05,2.35) -- (1.05,-3.85);

\node[rbox, font=\small] (abstractmdp) at (3.2,1.2)
{Abstract MDP\\$M_\phi=(S_\phi,A,P_\phi,\gamma)$};

\node[rbox, font=\small] (piabs) at (3.2,-0.35)
{Observed abstract\\expert policy $\pi_\phi^\star$};

\node[mbox] (feasible) at (3.2,-2.05)
{Abstract feasible reward \\ class $\EC_\phi(r_\phi)$};

\node[rbox, font=\small] (rsel) at (3.2,-3.4)
{Choose $\bar r$ in $\EC_\phi(r_\phi)$};

\draw[arr] (rsel) -- (rlift);
\draw[arr] (abstractmdp) -- (piabs);
\draw[arr] (piabs) -- node[right, font=\footnotesize] {MaxEnt IRL} (feasible);
\draw[arr] (feasible) -- (rsel);

\draw[arr] (rlift) -- (rplan);
\draw[arr] (rplan) -- (eval);

\draw[arr] (concretemdp.east) -- node[
    above,
    xshift=-4pt,
    font=\normalsize,
    rounded corners=2pt,
    inner sep=1.5pt
] {$\boldsymbol{\phi}$} (abstractmdp.west);

\end{tikzpicture}
\caption{Overview of IRL under state abstractions. The learner observes an abstract expert policy $\pi_\phi^\star$, characterizes the abstract feasible reward class, selects an abstract representative $\bar r$, lifts it to the concrete MDP, replans there, and evaluates the resulting policy under the true reward $r^\star$.}
\label{fig:overview-diagram}
\vspace{-5mm}
\end{figure}
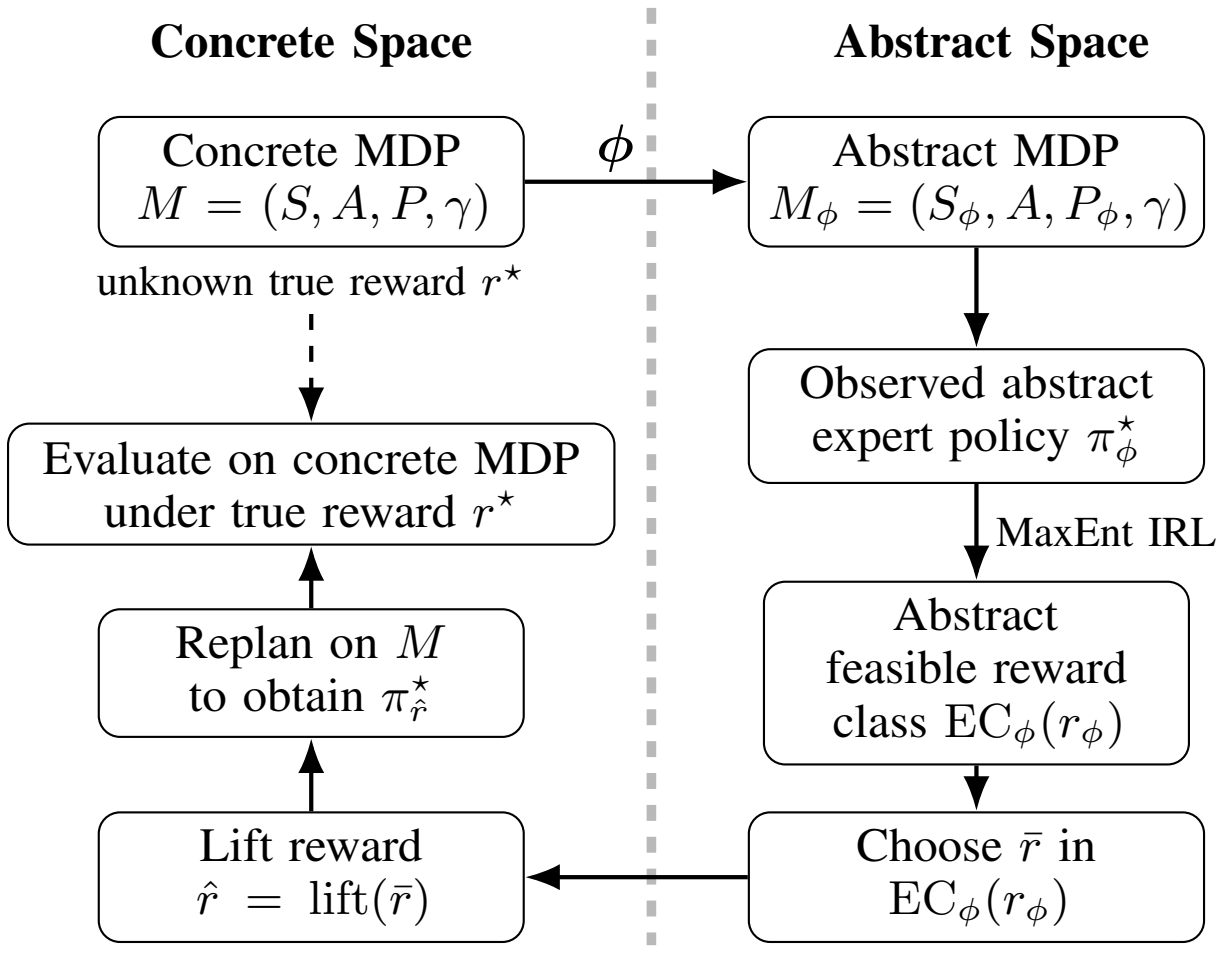

\section{Preliminaries}

\subsection{Markov decision processes and MaxEnt RL}

We consider a discounted infinite-horizon Markov decision process (MDP):
\[
\M=(S,A,P,\gamma,r),
\]
where $S$ is a finite state space, $A$ is a finite action space, $P:S\times A\to \Delta(S)$ is the transition kernel, $\gamma\in[0,1)$ is the discount factor, and $r:S\times A\to \R$ is the reward function. An MDP without the reward function is denoted $\mathcal{M} \setminus r$, called an \emph{MDP model}. A stationary policy $\pi:S\to \Delta(A)$ maps each state to a distribution over actions. We consider the Maximum Entropy RL (MaxEnt RL) objective:
\begin{equation}
V_r^\pi(s)
=
\E^\pi\!\left[
\sum_{t=0}^{\infty}\gamma^t\bigl(r(s_t,a_t)-\log \pi(a_t\mid s_t)\bigr)
\,\middle\vert\, s_0=s
\right].
\label{eq:maxent-value}
\end{equation}

The corresponding optimal value function $V_r^{\star}$ is the unique fixed point of the soft Bellman operator~\cite{haarnoja2017reinforcement}:
\begin{equation}
(T_rV)(s)
=
\log \sum_{a\in A}
\exp\!\left(
 r(s,a)+\gamma\sum_{s'\in S}P(s'\mid s,a)V(s')
\right),
\label{eq:soft-bellman}
\end{equation}
and $T_r$ is a $\gamma$-contraction in $\norm{\cdot}_\infty$. The corresponding optimal policy is given by~\cite{haarnoja2017reinforcement}
\begin{equation}
\pi_r^{\star}(a\mid s)
\propto
\exp\!\left(
 r(s,a)+\gamma\sum_{s'\in S}P(s'\mid s,a)V_r^{\star}(s')
\right).
\label{eq:soft-policy}
\end{equation}

{For a fixed stationary policy $\pi:S\to\Delta(A)$ and reward $r:S\times A\to\R$, define the soft policy-evaluation operator $(T_r^\pi V)(s)$ as:
\begin{equation}
\E^\pi \!\!
\left[
r(s,a)-\log \pi(a\mid s)
+\gamma\sum_{s'\in S}P(s'\mid s,a)V(s')
\right].
\label{eq:soft-policy-evaluation}
\end{equation}
Then $V_r^\pi$ in \eqref{eq:maxent-value} is the unique fixed point of $T_r^\pi$, and $T_r^\pi$ is a $\gamma$-contraction in $\norm{\cdot}_\infty$ \cite{geist2019theory}.
}

\subsection{MaxEnt IRL characterization}

The key inverse-RL fact used throughout the paper is that, for a fixed full-support policy, the set of inducing rewards forms an affine set parameterized by the soft value function.

\begin{proposition}[MaxEnt reward characterization\cite{cao2021identifiability}] 
\label{prop:maxent-reward-characterization}
Let $\pi:S\to\Delta(A)$ be a stationary policy with full support, and let $V:S\to\R$ be any function. Define
\begin{equation}
r_{\pi,V}(s,a)
:=
\log \pi(a\mid s)
-\gamma\sum_{s'\in S}P(s'\mid s,a)V(s')
+V(s).
\label{eq:maxent-reward-char}
\end{equation}
Then $\pi$ is a MaxEnt-optimal policy for the reward $r_{\pi,V}$, and $V$ is the corresponding soft value function.
\end{proposition}

Proposition~\ref{prop:maxent-reward-characterization} shows that the rewards inducing a fixed policy form an affine set. This is precisely the source of reward non-identifiability in MaxEnt IRL, and it is why the feasible reward set rather than a single recovered reward is the natural object in our abstraction setting.

\subsection{State abstractions and model irrelevance}

Let $\phi:S\to \Sphi$ be a surjective state aggregation map. We write
\[
\phi^{-1}(z)=\set{s\in S:\phi(s)=z}
\]
for the block corresponding to $z\in \Sphi$. Suppose the abstraction is equipped with fixed nonnegative weights $w(s,a)$ on each block, satisfying
\[
\sum_{s\in \phi^{-1}(z)} w(s,a)=1
\]
for every $z\in \Sphi$ and $a\in A$. \rev{These weights specify how the concrete states within a block are
weighted when aggregating their rewards and transition probabilities.} Given a concrete reward $r:S\times A\to\R$, the abstract MDP induced by $\phi$ is
\[
\Mphi=(\Sphi,A,P_\phi,\gamma),
\]
with abstract transition kernel and abstract reward defined by the fixed weighting rule:
\begin{equation}
P_\phi(z'\mid z,a)
=
\sum_{s\in \phi^{-1}(z)} w(s,a)\, P\bigl(\phi^{-1}(z')\mid s,a\bigr),
\label{eq:abstract-transition}
\end{equation}
\begin{equation}
r_\phi(z,a)
=
\sum_{s\in \phi^{-1}(z)} w(s,a)\, r(s,a).
\label{eq:abstract-reward}
\end{equation}

\begin{definition}[Exact abstraction]
\label{def:exact-abstraction}
The abstraction map $\phi$ is \emph{exact} if whenever $\phi(s_1)=\phi(s_2)$, one has
\[
r(s_1,a)=r(s_2,a),
\qquad
P(z\mid s_1,a)=P(z\mid s_2,a)
\]
for every action $a\in A$ and every abstract state $z\in \Sphi$.
\end{definition}

\begin{definition}[$(\epsR,\epsP)$-approximate model irrelevance]
\label{def:approx-mi}
The abstraction map $\phi$ is $(\epsR,\epsP)$-approximate model-irrelevant if whenever $\phi(s_1)=\phi(s_2)$, one has
\[
\abs{r(s_1,a)-r(s_2,a)}\le \epsR,
\]
and
\[
\sum_{z\in \Sphi}\abs{P(z\mid s_1,a)-P(z\mid s_2,a)}\le \epsP
\]
for every action $a\in A$   \rev{ where $P(z\mid s_i,a)$ is a shorthand for $\sum_{s\in \phi^{-1}(z)} P(s\mid s_i,a)$.}
\end{definition}

\subsection{Lifting, shaping, and reward-equivalence classes}

We will also use potential-based reward shaping. In MaxEnt RL, adding a shaping term generated by a state potential changes the reward but preserves the induced optimal policy, shifting the value function only by a state-dependent offset. This motivates the reward-equivalence classes introduced below. For any function $f(z, \cdot)$ where one argument is the abstract state $z$, the lift is defined as $\lift(f)(s,\cdot)$ = $f(\phi(s), \cdot)$.


We next introduce \emph{potential-based reward shaping}, which modifies a reward by adding a term induced by a state potential. For a concrete potential function $u:S\to\R$, define the concrete shaping operator $\Phi$ as: 
\begin{equation}
(\Phig u)(s,a)
:=
 u(s)-\gamma\sum_{s'\in S}P(s'\mid s,a)u(s').
\label{eq:ground-shaping}
\end{equation}
Similarly, for abstract potential function $\ubar:\Sphi\to\R$, define the abstract shaping operator
\begin{equation}
(\Phib \ubar)(z,a)
:=
 \ubar(z)-\gamma\sum_{z'\in \Sphi}P_\phi(z'\mid z,a)\ubar(z').
\label{eq:abstract-shaping}
\end{equation}
Due to Proposition~\ref{prop:maxent-reward-characterization}, the corresponding concrete and abstract reward-equivalence classes are:
\begin{equation}
\begin{aligned}
\EC(r) &:= \set{r+\Phig u:\;u:S\to\R},\\
\EC_\phi(\rbar) &:= \set{\rbar+\Phib \ubar:\;\ubar:\Sphi\to\R}.
\end{aligned}
\label{eq:equivalence-classes}
\end{equation}
For any finite set $X$ and any function $f:X\to\mathbb{R}$, define
\[
\spann(f):=\max_{x\in X} f(x)-\min_{x\in X} f(x).
\]
We use this notation for functions on both state spaces and state-action spaces. Finally, for notational simplicity, we regard the abstraction as the pair consisting of the aggregation map and its fixed weighting rule, and suppress this dependence in the notation. Thus $\Mphi,P_\phi,r_\phi,\Phib,\EC_\phi,C_\phi$ are all understood with respect to this fixed weighted abstraction.
\section{Problem Formulation}\label{sec:problem-formulaton}

{In this section, we turn to the abstraction-based MaxEnt IRL setting studied in this paper. The learner observes an abstract expert policy on the abstract MDP, while the ultimate objective is to evaluate performance on the concrete MDP under the true reward as visualized in Figure~\ref{fig:overview-diagram}.}

\subsection{Problem Setup}\label{sec:prob-setup}

Let
$\M \setminus r=(S,A,P,\gamma)$
be a concrete MDP model with unknown (finite) true reward $\rstar:S\times A\to\R$. Let
$\Mphi \setminus r=(S_{\phi},A,P_{\phi},\gamma)$
be the abstract MDP model induced by a surjective abstraction map $\phi:S\to S_{\phi}$. Assume that the abstract expert policy $\piphi$ is MaxEnt-optimal on $\Mphi$ under the abstract reward $\rphi$, defined as in~\eqref{eq:abstract-reward}.  The rewards in the abstract MDP inducing the expert policy $\piphi$ is given by $\EC_{\phi}(\rphi)$. Lifting this set yields:
\[
\lift\bigl(\EC_{\phi}(\rphi)\bigr)
=
\bigl\{\lift(\rbar):\;\rbar\in \EC_{\phi}(\rphi)\bigr\},
\]
which is the set of lifted rewards in the concrete MDP.
For any lifted reward $\rhat \in \lift\bigl(\EC_{\phi}(\rphi)\bigr)$, let $\pi_{\rhat}^{\star}$ denote a MaxEnt-optimal policy on the concrete MDP under reward $\rhat$. We measure the suboptimality of $\hat r$ with respect to any another reference reward $r$ as:

\begin{equation}
\Reg_{r}(\rhat)
:=
\norm{V_{r}^{\star}-V_{r}^{\pi_{\rhat}^{\star}}}_{\infty}.
\label{eq:general-reward-lifting-regret}
\end{equation}
In particular, $\Reg_{\rstar}(\rhat)$ measures the loss, under the true reward $\rstar$, incurred by planning on the concrete MDP using the lifted reward $\rhat$. For an abstract feasible reward $\rbar\in \EC_{\phi}(\rphi)$, the policy produced by reward lifting is $\pi_{\lift(\rbar)}^{\star}$, and its suboptimality is given by $\Reg_{\rstar}(\lift(\rbar))$. \\

As a baseline later, we also consider direct lifting of the abstract expert policy:
\begin{equation}\label{eq:pl-baseline}
\pil(a\mid s):=\piphi(a\mid \phi(s)).
\end{equation}
This avoids learning and lifting an abstract reward function, and instead directly deploys the abstract policy in the concrete MDP via the abstraction mapping $\phi$.

\subsection{Main questions}

The remainder of the paper is devoted to addressing the following questions:

\paragraph*{Q1: Reward distance geometry.}
How close is the lifted feasible reward set $\lift(\EC_{\phi}(\rphi))$ to the true concrete reward $\rstar$ and to its concrete equivalence class $\EC(\rstar)$?

\paragraph*{Q2: Reward-lifting suboptimality.}
What suboptimality guarantees can be proved for replanning on the concrete MDP with a lifted reward, both for an arbitrary representative and for the best representative in the lifted feasible family?

\paragraph*{Q3: Comparison with policy lifting.}
How do the reward-lifting guarantees compare to the suboptimality of directly lifting the abstract expert policy? \\

Each of these questions is addressed in Sections~\ref{sec:reward-distance-geometry}, 
\ref{sec:reward-lifting-regret}, and 
\ref{sec:policy-lifting-baseline} respectively.
\section{Analyzing Distances in Reward Space}
\label{sec:reward-distance-geometry}


{{} We now study how close rewards obtained from the lifted abstract feasible set can be to the true concrete reward. There are multiple ways to formalize this notion, and no single definition fully captures the geometry of the problem. One approach is to measure the distance between the true concrete reward \(r^\star\) and the entire lifted feasible set \(\lift\bigl(\EC_{\phi}(\rphi)\bigr)\). This perspective is independent of the choice of a specific abstract reward. Alternatively, one may select a particular abstract reward \(r_\phi\), lift it to the concrete MDP, and measure its distance to the ground-truth equivalence class \(\EC(r^\star)\). In this case, the resulting quantity depends on the chosen abstract reward. Both viewpoints provide meaningful insights into the geometry of the problem. Rather than committing to a single notion of distance, we consider multiple such distances and show how each captures a different aspect of the underlying reward landscape. } \\


Formally, fix a representative $\bar r \in \mathrm{EC}_\phi(r_\phi)$. We define:
\begin{equation}
\begin{aligned}
D_1 &:= \min_{\hat r \in \mathrm{lift}(\mathrm{EC}_\phi(\bar r))} \|r^\star - \hat r\|_\infty, \\
D_2(\bar r) &:= \min_{r \in \mathrm{EC}(r^\star)} \|\mathrm{lift}(\bar r) - r\|_\infty,\\
D_3 &:= \min_{\hat r \in \mathrm{lift}(\mathrm{EC}_\phi(\bar r))}
\min_{r \in \mathrm{EC}(r^\star)} \|\hat r - r\|_\infty, \\
D_4(\bar r) &:= \min_{\tilde r \in \mathrm{EC}(\mathrm{lift}(\bar r))} \|r^\star - \tilde r\|_\infty.
\end{aligned}
\label{eq:D3D4-def}
\end{equation}
Since $\bar r \in \mathrm{EC}_\phi(r_\phi)$, it follows that $\mathrm{EC}_\phi(\bar r) = \mathrm{EC}_\phi(r_\phi)$. Consequently, the quantities $D_1$ and $D_3$ are independent of the choice of representative $\bar r$, and we therefore refer to them as \textit{representative-independent}. In contrast, $D_2$ and $D_4$ may depend on the choice of $\bar r$, and are thus termed \textit{representative-dependent.} In order to highlight this dependence and clarify which $\bar r$ we are using, we denote $D_2$ and $D_4$ as a function of $\bar r$. The following proposition characterizes relationships that hold between the distances $D_1, D_2,D_3,D_4$, independent of the approximation quality of $\phi$.

\begin{proposition}
\label{prop:distance-identities}
For every $\bar r \in \mathrm{EC}_\phi(r_\phi)$, we have:
\begin{equation}
D_2(\bar r) = D_4(\bar r),
\qquad
D_3 \le D_1,
\qquad
D_3 \le D_2.
\label{eq:distance-identities}
\end{equation}
\end{proposition}

\begin{proof}
For $D_2(\bar r)=D_4(\bar r)$:
\[
D_2 = \min_{u} \|\mathrm{lift}(\bar r)-r^\star-\Phig u\|_\infty,
D_4 = \min_{u} \|r^\star-\mathrm{lift}(\bar r)-\Phig u\|_\infty.
\]
Replacing $u$ by $-u$ shows the two minima are equal, {{} thus $\Dtwo(\bar r) = \Dfour(\bar r)$}. The inequality $D_3\le D_1$ holds because $r^\star\in \mathrm{EC}(r^\star)$, so minimizing over the larger set $\mathrm{EC}(r^\star)$ cannot increase the distance. Similarly, $\mathrm{lift}(\bar r)\in \mathrm{lift}(\mathrm{EC}_\phi(\bar r))$, so minimizing over the larger lifted class gives $D_3\le D_2$.
\end{proof}
Note that we drop $D_4$ from our considerations in the rest of the paper as it is always equal to $D_2$. {{}To bound the remaining distances, we first isolate the source of error arising from the mismatch between the abstract and concrete dynamics. We capture this via the commutator error function:
\begin{multline*}
(C_\phi \bar u)(s,a)
:=\\
\quad\;\;\gamma\Bigg(
\sum_{s'\in S}P(s' | s,a)\bar u(\phi(s'))
-
\sum_{z'\in S_\phi}P_\phi(z' | \phi(s),a)\bar u(z')
\Bigg),
\end{multline*}
where $\bar u:S_\phi \to \mathbb{R}$.}
This term measures the mismatch between the concrete and abstract transition models when both are applied to the same abstract state function. {As a consequence, we can write the difference between two lifted rewards using a potential-based shaping term and a commutator error term.}


\begin{proposition}
\label{prop:commutator-decomposition}
Let $\bar r_1,\bar r_2 \in \mathrm{EC}_\phi(r_\phi)$, which implies that there exist abstract potentials $\bar u_1, \bar u_2$ satisfying
\[
\bar r_1-\bar r_2 = \bar\Phi (\bar u_1 - \bar u_2).
\]
Letting $\delta := \bar u_1 - \bar u_2$, we have:
\begin{equation}
\mathrm{lift}(\bar r_1)-\mathrm{lift}(\bar r_2)
= \Phi(L\delta)+C_\phi\delta.
\label{eq:lift-commutator-identity}
\end{equation} 
\end{proposition}

\begin{proof}
For \eqref{eq:lift-commutator-identity}, evaluate both sides at $(s,a)$:
\begin{align*}
&\mathrm{lift}(\bar r_1)(s,a)-\mathrm{lift}(\bar r_2)(s,a)
=
(\bar\Phi \delta)(\phi(s),a) \\
&=
\delta(\phi(s))
-
\gamma\sum_{z'\in S_\phi} P_\phi(z'\mid \phi(s),a)\delta(z').
\end{align*}
Adding and subtracting $\gamma\sum_{s'}P(s'\mid s,a)\delta(\phi(s'))$ gives
\begin{align*}
&\mathrm{lift}(\bar r_1)(s,a)-\mathrm{lift}(\bar r_2)(s,a)= \\
&
\delta(\phi(s))
-
\gamma\sum_{s'\in S} P(s'\mid s,a)\delta(\phi(s')) \\
& +
\gamma\Bigg(
\sum_{s'\in S} P(s'| s,a)\delta(\phi(s'))
-
\sum_{z'\in S_\phi} P_\phi(z'| \phi(s),a)\delta(z')
\Bigg),
\end{align*}
which is exactly \eqref{eq:lift-commutator-identity}.
\end{proof}

{{}Building on the decomposition in Proposition~\ref{prop:commutator-decomposition}, we show that under approximate model-irrelevance, the representative-independent quantities $D_1$ and $D_3$ are controlled solely by $\epsilon_R$. In contrast, the representative-dependent quantity $D_2(\bar r)$ incurs an additional penalty from the commutator term.}

\begin{theorem}
\label{thm:main-distance-bounds}
Assume that $\phi$ is $(\epsilon_R,\epsilon_P)$-approximate model-irrelevant, and let $\bar r \in \mathrm{EC}_\phi(r_\phi)$ with
$\bar r = r_\phi + \bar\Phi\bar u$. Then:
\begin{equation}
D_1 \le \epsilon_R,
\qquad
D_3 \le \epsilon_R,
\label{eq:D1-D3-upper}
\end{equation}
and:
\begin{equation}
D_2(\bar r)
\le
\epsilon_R + \|C_\phi\bar u\|_\infty
\le
\epsilon_R + \frac{\gamma\epsilon_P}{2}\operatorname{span}(\bar u).
\label{eq:D2-upper-main}
\end{equation}
\end{theorem}

\begin{proof}
Trivially $r_\phi \in\mathrm{EC}_\phi(r_\phi) = \mathrm{EC}_\phi(\bar r)$,
hence $\mathrm{lift}(r_\phi)\in \mathrm{lift}(\mathrm{EC}_\phi(\bar r))$, and thus:
\[
D_1
\le
\|r^\star-\mathrm{lift}(r_\phi)\|_\infty.
\]
Now fix $(s,a)$ and let $z=\phi(s)$. Since $r_\phi(z,a)=\sum_{\bar s\in \phi^{-1}(z)} w(\bar s,a)\,r^\star(\bar s,a)$ is a convex combination and each $r^\star(\bar s,a)$ differs from $r^\star(s,a)$ by at most $\epsilon_R$ {{}(Definition~\ref{def:approx-mi})}, we have:
\[
|r^\star(s,a)-r_\phi(z,a)| \le \epsilon_R.
\]
Therefore $\|r^\star-\mathrm{lift}(r_\phi)\|_\infty\le \epsilon_R$, which proves $D_1\le \epsilon_R$. The bound $D_3\le \epsilon_R$ then follows from Proposition~\ref{prop:distance-identities}.

For $D_2$,
using Proposition~\ref{prop:commutator-decomposition} with $\bar r_1 = r_\phi + \bar\Phi\bar u$ and $\bar r_2 = r_\phi$, then substracting $r^\star$ from both sides yields:
\[
\mathrm{lift}(\bar r)-r^\star
=
\bigl(\mathrm{lift}(r_\phi)-r^\star\bigr) + \Phi(L\bar u) + C_\phi\bar u.
\]
Minimizing over $\mathrm{EC}(r^\star)$ absorbs the concrete shaping term $\Phi(L\bar u)$, so:
\begin{align}
D_2(\bar r) &\le \|\mathrm{lift}(r_\phi)-r^\star+C_\phi\bar u\|_\infty \notag \\
&\le \|\mathrm{lift}(r_\phi)-r^\star\|_\infty + \|C_\phi\bar u\|_\infty \notag
\end{align}
The first term is at most $\epsilon_R$, and we can bound the second by $\spann(\bar u)$. Fix $(s,a)$ and let $z=\phi(s)$. Define probability vectors on $S_\phi$ by
\[
p_{s,a}(z') := P(\phi^{-1}(z')\mid s,a),
\qquad
\bar p_{z,a}(z') := P_\phi(z'\mid z,a).
\]
Then $(C_\phi \bar u)(s,a)=\gamma\langle p_{s,a}-\bar p_{z,a},\bar u\rangle$. By definition of $P_\phi$,
\[
\bar p_{z,a}
=
\sum_{\bar s\in \phi^{-1}(z)} w(\bar s,a)\, p_{\bar s,a}.
\]
As $\bar p_{z,a}$ is a convex combination of $p_{\bar s,a}$ for $\bar s\in \phi^{-1}(z)$,
\begin{align*}
\|p_{s,a}-\bar p_{z,a}\|_1
&\le
\sum_{\bar s\in \phi^{-1}(z)} w(\bar s,a)\, \|p_{s,a}-p_{\bar s,a}\|_1
\le \epsilon_P.
\end{align*}
By noting that
$
|\langle p-q,\bar u\rangle|
\le
\frac{1}{2}\|p-q\|_1\operatorname{span}(\bar u)
$ for any probability vectors $p$ and $q$,
for probability vectors $p_{s,a}$ and $\bar p_{z,a}$, we obtain:
\[
|(C_\phi \bar u)(s,a)|
\le
\frac{\gamma\epsilon_P}{2}\operatorname{span}(\bar u).
\]
Taking the maximum over $(s,a)$ proves \eqref{eq:D2-upper-main}.
\end{proof}

These bounds give two complementary geometric views of the lifted reward family. The quantities \(D_1\) and \(D_3\) are family-level distances: they show that the lifted abstract class, as a whole, remains within \(\epsilon_R\) of the true concrete reward. In contrast, \(D_2=D_4\) are representative-level distances: once a specific abstract reward \(\bar r\) is chosen, an extra commutator term appears, reflecting how that representative interacts with the mismatch between abstract and concrete dynamics. Thus, \(D_1\) and \(D_3\) capture the overall closeness of the lifted family, while \(D_2\) and \(D_4\) measure the distortion caused by committing to a particular representative. To make the effect of the chosen abstract reward \(\bar r\) more explicit, we rewrite the bounds on \(D_2\) and \(D_4\) in terms of the deviation of \(\bar r\) from \(r_\phi\).
\begin{corollary}
\label{cor:span-u-from-rbar}
For any representative $\bar r = r_\phi + \bar\Phi\bar u$, we have:
\begin{equation}
(1-\gamma)\operatorname{span}(\bar u)
\le
\operatorname{span}(\bar r-r_\phi)
\le
2\|\bar r-r_\phi\|_\infty.
\label{eq:span-u-main}
\end{equation}
Consequently,
\begin{equation}
D_2(\bar r)
\le
\epsilon_R + \frac{\gamma\epsilon_P}{1-\gamma}\|\bar r-r_\phi\|_\infty.
\label{eq:D2-from-rbar-minus-rphi}
\end{equation}
\end{corollary}

\begin{proof}
Because $\bar r-r_\phi = \bar\Phi\bar u$, it suffices to show that:
\[
(1-\gamma)\operatorname{span}(\bar u)
\le
\operatorname{span}(\bar\Phi\bar u).
\]
Let $M=\max_z \bar u(z)$ and $m=\min_z \bar u(z)$, attained at $z^+$ and $z^-$. For any action $a$,
\begin{align*}
(\bar\Phi\bar u)(z^+,a)
&=
M-\gamma\sum_{z'\in S_\phi} P_\phi(z'\mid z^+,a)\bar u(z')
\ge
(1-\gamma)M, \\
(\bar\Phi\bar u)(z^-,a)
&=
m-\gamma\sum_{z'\in S_\phi} P_\phi(z'\mid z^-,a)\bar u(z')
\le
(1-\gamma)m.
\end{align*}
Subtracting gives the first inequality in \eqref{eq:span-u-main}. The second follows from $\operatorname{span}(\bar u)\le 2\|\bar u\|_\infty$. Finally, combining \eqref{eq:span-u-main} with \eqref{eq:D2-upper-main} yields \eqref{eq:D2-from-rbar-minus-rphi}.
\end{proof}

The bounds on \(D_2\) given by Equation~\ref{eq:D2-from-rbar-minus-rphi} also highlight the role of the chosen representative \(\bar r\). In particular, the tightest upper bound is obtained when \(\bar r = r_\phi\), but this choice is not feasible in practice since \(r_\phi\) is unknown. This suggests seeking a principled alternative representative for which the bound becomes independent of the specific choice of \(\bar r\). We present such a choice, and the resulting bound, in Corollary~\ref{cor:min-reward-span-selector}.

\begin{corollary}
\label{cor:min-reward-span-selector}
Let
\begin{equation}
\bar r_{\min}
\in
\arg\min_{\bar r\in \mathrm{EC}_\phi(r_\phi)} \operatorname{span}(\bar r),
\label{eq:rmin-def}
\end{equation}
and write $\bar r_{\min} = r_\phi + \bar\Phi\bar u_{\min}$. Then
\begin{equation}
\operatorname{span}(\bar u_{\min})
\le
\frac{2}{1-\gamma}\operatorname{span}(r_\phi),
\label{eq:span-umin}
\end{equation}
and consequently
\begin{equation}
D_2(\bar r_{\min})
\le
\epsilon_R + \frac{\gamma\epsilon_P}{1-\gamma}\operatorname{span}(r_\phi).
\label{eq:D2-min-selector}
\end{equation}
\end{corollary}

\begin{proof}
Since $r_\phi\in \mathrm{EC}_\phi(r_\phi)$, the minimizing property of $\bar r_{\min}$ implies:
\[
\operatorname{span}(\bar r_{\min}) \le \operatorname{span}(r_\phi).
\]
Therefore,
\[
\operatorname{span}(\bar r_{\min}-r_\phi)
\le
\operatorname{span}(\bar r_{\min}) + \operatorname{span}(r_\phi)
\le
2\operatorname{span}(r_\phi).
\]
Applying \eqref{eq:span-u-main} to $\bar r_{\min}-r_\phi = \bar\Phi\bar u_{\min}$ gives \eqref{eq:span-umin}. Substituting \eqref{eq:span-umin} into \eqref{eq:D2-upper-main} yields \eqref{eq:D2-min-selector}.
\end{proof}

{{} Since all of the results so far only provide upper bounds, a natural question is whether these distances can be made arbitrarily small under an approximately model-irrelevant abstraction. In general, however, this is not possible: such abstractions inherently admit a nonzero residual error.} 

\begin{proposition}
\label{prop:D1-lower-bound}
For every abstraction $\phi$,
\begin{equation}
D_1
\ge
\frac{1}{2}
\max_{z\in S_\phi,\, a\in A}
\left(
\max_{s\in \phi^{-1}(z)} r^\star(s,a)
-
\min_{s\in \phi^{-1}(z)} r^\star(s,a)
\right).
\label{eq:D1-lower-bound}
\end{equation}
\end{proposition}

\begin{proof}
Every element of $\mathrm{lift}(\mathrm{EC}_\phi(\bar r))$ is constant on each block-action pair $(\phi^{-1}(z),a)$. Fix such a pair. The best constant approximation in $\ell_\infty$ to the set $\{r^\star(s,a): s\in \phi^{-1}(z)\}$ has error equal to half of its range. Since this lower bound applies to every block-action pair simultaneously, maximizing over $(z,a)$ proves \eqref{eq:D1-lower-bound}.
\end{proof}

However, when the abstraction map is exact in the sense of Definition~\ref{def:exact-abstraction}, this residual error disappears, as we show in the next result.

\begin{corollary}
\label{cor:exact-all-zero}
If $\phi$ is exact, then for every $\bar r \in \mathrm{EC}_\phi(r_\phi)$, we have:
\begin{equation}
D_1 = D_2 = D_3 = D_4 = 0.
\label{eq:exact-all-zero}
\end{equation}
\end{corollary}

\begin{proof}
Exactness implies $\epsilon_R=0$, so Theorem~\ref{thm:main-distance-bounds} gives $D_1\le 0$ and $D_3\le 0$. It also implies $C_\phi\equiv 0$, so \eqref{eq:D2-upper-main} gives $D_2=D_4\le 0$. Since all four quantities are nonnegative, they must all be zero.
\end{proof}

\section{Suboptimality Bounds for Reward Lifting}
\label{sec:reward-lifting-regret}

We now translate the distance quantities from Section~\ref{sec:reward-distance-geometry} into control guarantees for replanning on the concrete MDP with a lifted feasible reward. For the analysis based on representative-independent distances, we focus on \(D_3\), since it provides the tighter bound by Proposition~\ref{prop:distance-identities}. Before proving the main results of this section, we introduce and prove two useful lemmas. First, we connect the difference in value functions with the difference in the rewards.

\begin{lemma}
\label{lem:value-perturbation}
Let $r,\tilde r:S\times A\to\R$ be two rewards on the same MDP $\M=(S,A,P,\gamma)$. Then
\begin{equation}
\sup_{\pi}\norm{V_r^{\pi}-V_{\tilde r}^{\pi}}_{\infty}
\le
\frac{\norm{r-\tilde r}_{\infty}}{1-\gamma}
\label{eq:fixed-policy-perturbation}
\end{equation}
and
\begin{equation}
\norm{V_r^{\star}-V_{\tilde r}^{\star}}_{\infty}
\le
\frac{\norm{r-\tilde r}_{\infty}}{1-\gamma}.
\label{eq:optimal-value-perturbation}
\end{equation}
\end{lemma}

\begin{proof}
For any fixed policy $\pi$, we have:
\[
V_r^{\pi}-V_{\tilde r}^{\pi}
=
(I-\gamma P^{\pi})^{-1}(r^{\pi}-\tilde r^{\pi}),
\]
where
\begin{align}
r^{\pi}(s)
&:=
\sum_{a\in A}\pi(a\mid s)\bigl(r(s,a)-\log \pi(a\mid s)\bigr) \notag \\
{}P^\pi(s, s') &:= \sum_{a \in A} \pi(a|s) P(s' | s, a)\notag
\end{align}
and likewise for $\tilde r^{\pi}$. The entropy terms cancel in the difference, so $\norm{r^{\pi}-\tilde r^{\pi}}_{\infty}\le \norm{r-\tilde r}_{\infty}$. Taking sup norms and using $\norm{(I-\gamma P^{\pi})^{-1}}_{\infty}\le (1-\gamma)^{-1}$ \cite{puterman2014markov} yields \eqref{eq:fixed-policy-perturbation}. The bound \eqref{eq:optimal-value-perturbation} follows by taking the supremum over $\pi$ on both sides of the pointwise inequality:
\[
V_r^\pi(s)\le V_{\tilde r}^\pi(s)+\frac{\norm{r-\tilde r}_\infty}{1-\gamma},
\qquad \forall s\in S,
\]
{{} By symmetry, the same logic holds for $V_{\tilde r}^\star(s) - V_r^\star(s)$, implying that the inequality holds for the absolute difference $|V_r^\star(s) - V_{\tilde r}^\star(s)|$ at every state $s$.}
\end{proof}

Next, we show that the difference between value functions of shaped rewards can be computed in closed-form rather than bounded.

\begin{lemma}
\label{lem:shaping-invariance}
Let $r:S\times A\to\R$ and $u:S\to\R$, and define $\tilde r:=r+\Phig u$. Then for every stationary policy $\pi$,
\begin{equation}
V_{\tilde r}^{\pi}=V_r^{\pi}+u.
\label{eq:shaping-invariance-policy}
\end{equation}
Consequently,
\begin{equation}
V_{\tilde r}^{\star}=V_r^{\star}+u,
\qquad
\pi_{\tilde r}^{\star}=\pi_r^{\star}.
\label{eq:shaping-invariance-optimal}
\end{equation}
\end{lemma}

\begin{proof}
Fix a policy $\pi$ and an initial state $s_0=s$. By the definition of $\Phig u$ in \eqref{eq:ground-shaping},
\begin{align*}
&\sum_{t=0}^{\infty}\gamma^t\bigl(\tilde r(s_t,a_t)-r(s_t,a_t)\bigr) \\
&= \sum_{t=0}^{\infty}\gamma^t\left(u(s_t)-\gamma\sum_{s'\in S}P(s'\mid s_t,a_t)u(s')\right).
\end{align*}
Taking expectation under $\pi$ and using the Markov property gives the telescoping sum
\begin{align*}
&\E^{\pi}\!\left[\sum_{t=0}^{\infty}\gamma^t\bigl(\tilde r(s_t,a_t)-r(s_t,a_t)\bigr)\,\middle\vert\,s_0=s\right]\\
&=
\E^{\pi}\!\left[\sum_{t=0}^{\infty}\gamma^t\bigl(u(s_t)-\gamma u(s_{t+1})\bigr)\,\middle\vert\,s_0=s\right]
=
 u(s),
\end{align*}
because $u$ is bounded on the finite state space and $\gamma^t u(s_t)\to 0$ in expectation. The entropy terms in the value definition are unchanged, which proves \eqref{eq:shaping-invariance-policy}. Taking the supremum over $\pi$ gives the first identity in \eqref{eq:shaping-invariance-optimal}, and the second follows because adding the same state-dependent term $u$ to every policy value does not change the maximizing policies \cite{cao2021identifiability}.
\end{proof}

{We now present the main results of this section. For a chosen representative \(\bar r \in \EC_{\phi}(r_{\phi})\), the suboptimality of lifting \(\bar r\) is bounded by a constant multiple of \(\Dtwo(\bar r)\).}

\begin{theorem}
\label{thm:arbitrary-regret-via-D2}
Let $\bar r\in \EC_{\phi}(r_{\phi})$ and set $\hat r:=\lift(\bar r)$. Then
\begin{equation}
\Reg_{\rstar}(\hat r)
\le
\frac{2\Dtwo(\bar r)}{1-\gamma}.
\label{eq:regret-via-D2}
\end{equation}
\end{theorem}

\begin{proof}
Since $\EC(\rstar)=\rstar+\mathrm{Im}(\Phig)$ is a closed affine subset of the finite-dimensional space $\R^{S\times A}$, the distance from the fixed point $\hat r$ to $\EC(\rstar)$ is attained.
Let $\tilde r\in \EC(\rstar)$ attain the minimum in the definition of $\Dtwo$, so that
\[
\norm{\hat r-\tilde r}_{\infty}=\Dtwo(\bar r).
\]
Since $\tilde r\in \EC(\rstar)$, there exists $u:S\to\R$ such that $\tilde r=\rstar+\Phig u$. We can thus apply Lemma 2, by picking $r = \rstar$, $\pi = \pi^\star_{\hat r}$ and subtracting (26) from (27) to get:
$$
V^\star_{\tilde r} - V^{\pi^\star_{\hat r}}_{\tilde r} =V^\star_{\rstar} - V^{\pi^\star_{\hat r}}_{\rstar}
$$
Hence:
\[
\Reg_{\rstar}(\hat r)
=
\Reg_{\tilde r}(\hat r).
\]
Now decompose:
\[
V_{\tilde r}^{\star}-V_{\tilde r}^{\pi_{\hat r}^{\star}}
=
\bigl(V_{\tilde r}^{\star}-V_{\hat r}^{\star}\bigr)
+
\bigl(V_{\hat r}^{\pi_{\hat r}^{\star}}-V_{\tilde r}^{\pi_{\hat r}^{\star}}\bigr).
\]
Applying Lemma~\ref{lem:value-perturbation} to the optimal values and to the fixed policy $\pi_{\hat r}^{\star}$ yields:
\[
\Reg_{\tilde r}(\hat r)
\le
\frac{\norm{\tilde r-\hat r}_{\infty}}{1-\gamma}
+
\frac{\norm{\tilde r-\hat r}_{\infty}}{1-\gamma}
=
\frac{2\Dtwo}{1-\gamma}.
\]
\end{proof}



{{} As a direct consequence of Theorem~\ref{thm:arbitrary-regret-via-D2}, we can also obtain the loss incurred when choosing $\bar r_{\min}$ as the representative reward.}
\begin{corollary}
\label{cor:selector-regret-span-rphi}
For $\bar r_{\min}$ defined in Equation~\eqref{eq:rmin-def}, we have:
\begin{equation}
\Reg_{\rstar}(\lift(\bar r_{\min}))
\le
\frac{2\epsR}{1-\gamma}
+
\frac{2\gamma\epsP}{(1-\gamma)^2}\spann(r_{\phi}).
\label{eq:selector-regret-span-rphi}
\end{equation}
\end{corollary}

\begin{proof}
Follows from Theorem~\ref{thm:arbitrary-regret-via-D2} and Corollary~\ref{cor:min-reward-span-selector}. 
\end{proof}

{{} We now turn to the representative-independent setting, which captures the best loss one can hope for when lifting the entire feasible abstract reward set rather than committing to a single representative. As expected, this quantity is controlled by \(\Dthree\) rather than \(\Dtwo\). }

\begin{theorem}
\label{thm:benchmark-regret-via-D3}
The lifted feasible set satisfies
\begin{equation}
\min_{\hat r\in \lift\bigl(\EC_{\phi}(r_{\phi})\bigr)}
\Reg_{\rstar}(\hat r)
\le
\frac{2\Dthree}{1-\gamma} \le \frac{2\epsR}{1-\gamma}.
\label{eq:benchmark-regret-via-D3}
\end{equation}
\end{theorem}

\begin{proof}
Since $\lift\bigl(\EC_{\phi}(r_{\phi})\bigr)$ and $\EC(\rstar)$ are closed affine subsets of the finite-dimensional space $\R^{S\times A}$, the minimum defining $\Dthree$ is attained.
Choose $\hat r_{\mathrm{best}}\in \lift\bigl(\EC_{\phi}(r_{\phi})\bigr)$ and $\tilde r_{\mathrm{best}}\in \EC(\rstar)$ attaining the minimum in the definition of $\Dthree$, so that:
\[
\norm{\hat r_{\mathrm{best}}-\tilde r_{\mathrm{best}}}_{\infty}=\Dthree.
\]
Since $\tilde r_{\mathrm{best}}\in \EC(\rstar)$, Lemma~\ref{lem:shaping-invariance} gives:
\[
\Reg_{\rstar}(\hat r_{\mathrm{best}})
=
\Reg_{\tilde r_{\mathrm{best}}}(\hat r_{\mathrm{best}}).
\]
Applying the same decomposition as in the proof of Theorem~\ref{thm:arbitrary-regret-via-D2} and then Lemma~\ref{lem:value-perturbation} yields:
\[
\Reg_{\rstar}(\hat r_{\mathrm{best}})
\le
\frac{2\norm{\hat r_{\mathrm{best}}-\tilde r_{\mathrm{best}}}_{\infty}}{1-\gamma}
=
\frac{2\Dthree}{1-\gamma}.
\]
\end{proof}

{{} Given the bounds of Theorems~\ref{thm:arbitrary-regret-via-D2} and~\ref{thm:benchmark-regret-via-D3}, together with the zero-error recovery result of Corollary~\ref{cor:exact-all-zero}, it follows immediately that the incurred loss vanishes when the abstraction map \(\phi\) is exact. In the next section, we study the suboptimality guarantees of the policy lifting baseline introduced in Section~\ref{sec:prob-setup}.}

\section{Policy lifting as a baseline}
\label{sec:policy-lifting-baseline}

In this section, we analyze the performance of direct policy lifting introduced in Section~\ref{sec:prob-setup}. While it is not a potential substitute for reward lifting as it does not recover a reward function, it is a conceptually easy baseline to compare the quality of the lifted rewards against. The next result, seen as an maximum-entropy analogue of the naive refinement used in abstraction-based RL \cite{tercan2025relation}, provides an upper bound on the loss incurred with direct policy lifting.
\begin{theorem}
\label{thm:policy-lifting-baseline}
Let $\pil$ be defined as in Equation~\eqref{eq:pl-baseline}. Then:
\begin{equation}
\norm{V_{\rstar}^{\star}-V_{\rstar}^{\pil}}_{\infty}
\le
\frac{2}{1-\gamma}\left(\epsR+\frac{\gamma\epsP}{2}\spann\bigl(V_{\rphi}^{\star}\bigr)\right).
\label{eq:policy-lifting-baseline-bound}
\end{equation}
\end{theorem}

\begin{proof}
Let $V_{\rphi}^{\star}$ be the optimal soft value on the abstract MDP $\Mphi$, and define the lifted value approximation:
\[
\widetilde V(s):=V_{\rphi}^{\star}(\phi(s)).
\]
For $s\in S$ and $a\in A$, define:
\[
q(s,a):=\rstar(s,a)+\gamma\sum_{s'\in S}P(s'\mid s,a)\widetilde V(s'),
\]
and:
\[
\bar q(s,a):=\rphi(\phi(s),a)+\gamma\sum_{z'\in S_\phi}P_\phi(z'\mid \phi(s),a)V_{\rphi}^{\star}(z').
\]
Fix $s\in S$ and let $z=\phi(s)$. Define probability vectors on $S_\phi$ by:
\[
p_{s,a}(z'):=P(\phi^{-1}(z')\mid s,a),
\qquad
\bar p_{z,a}(z'):=P_\phi(z'\mid z,a).
\]
Since $\rphi(z,a)$ and $\bar p_{z,a}$ are convex combinations over $\phi^{-1}(z)$ with weights $w(\cdot,a)$, approximate model irrelevance gives
\[
\abs{\rstar(s,a)-\rphi(z,a)}\le \epsR,
\qquad
\norm{p_{s,a}-\bar p_{z,a}}_1\le \epsP.
\]
Therefore,
\begin{align*}
\abs{q(s,a)-\bar q(s,a)}
&\le
\abs{\rstar(s,a)-\rphi(z,a)}
\\
& \quad\hspace{2cm} + \gamma\abs{\inner{p_{s,a}-\bar p_{z,a}}{V_{\rphi}^{\star}}} \\
&\le
\epsR+
\frac{\gamma\epsP}{2}\spann\bigl(V_{\rphi}^{\star}\bigr),
\end{align*}
where the second line uses
$
|\langle p-q, V_{\rphi}^{\star} \rangle|
\le
\frac{1}{2}\|p-q\|_1\operatorname{span}(V_{\rphi}^{\star})
$. Set:
\[
\eta:=\epsR+\frac{\gamma\epsP}{2}\spann\bigl(V_{\rphi}^{\star}\bigr).
\]
Since the soft Bellman operator is $1$-Lipschitz with respect to the action-value vector in sup norm \cite{haarnoja2017reinforcement}, we have
$
\norm{T_{\rstar}\widetilde V-\widetilde V}_{\infty}\le \eta.
$
By $\gamma$-contractivity of the soft Bellman operator,
\begin{equation}
\norm{V_{\rstar}^{\star}-\widetilde V}_{\infty}
\le
\frac{\eta}{1-\gamma}.
\label{eq:policy-baseline-part1}
\end{equation}
Next, because $\widetilde V$ is obtained by lifting the abstract optimal value and $\pil(a\mid s)=\piphi(a\mid \phi(s))$, we also get
$
\norm{T_{\rstar}^{\pil}\widetilde V-\widetilde V}_{\infty}\le \eta,
$
where $T_{\rstar}^{\pil}$ is the policy-evaluation operator for $\pil$ under reward $\rstar$. Contractivity of this operator yields:
\begin{equation}
\norm{V_{\rstar}^{\pil}-\widetilde V}_{\infty}
\le
\frac{\eta}{1-\gamma}.
\label{eq:policy-baseline-part2}
\end{equation}
Combining \eqref{eq:policy-baseline-part1} and \eqref{eq:policy-baseline-part2} gives:
\[
\norm{V_{\rstar}^{\star}-V_{\rstar}^{\pil}}_{\infty}
\le
\frac{2\eta}{1-\gamma}.
\]
Substituting the definition of $\eta$ proves \eqref{eq:policy-lifting-baseline-bound}.
\end{proof}

Since Theorem~\ref{thm:policy-lifting-baseline} uses $\spann\bigl(V_{\rphi}^{\star}\bigr)$ in its upper bound, it is not directly comparable to the bounds of the previous section. Thus, we provide a result that gives the upper bound in terms of $\spann(\rphi)$ instead.

\begin{corollary}
\label{cor:policy-lifting-span-rphi}
Let $\pil$ be defined as in Equation~\eqref{eq:pl-baseline}. Then:
\begin{equation}
\norm{V_{\rstar}^{\star}-V_{\rstar}^{\pil}}_{\infty}
\le
\frac{2\epsR}{1-\gamma}
+
\frac{\gamma\epsP}{(1-\gamma)^2}\spann(\rphi).
\label{eq:policy-lifting-span-rphi}
\end{equation}
\end{corollary}

\begin{proof}
We just need to bound $\spann(V_{\rphi}^{\star})$ in terms of $\spann(\rphi)$.
Define
\[
Q_{\rphi}^{\star}(z,a)
:=
\rphi(z,a)+\gamma\sum_{z'\in S_\phi}P_\phi(z'\mid z,a)V_{\rphi}^{\star}(z').
\]
Then
\[
V_{\rphi}^{\star}(z)=\log\sum_{a\in A}\exp\bigl(Q_{\rphi}^{\star}(z,a)\bigr).
\]
Since log-sum-exp is $1$-Lipschitz in the sup norm \cite{boyd2004convex}, then for any $z,z'\in S_\phi$, we have:
\begin{align*}
\abs{V_{\rphi}^{\star}(z)-V_{\rphi}^{\star}(z')}
&\le
\max_{a\in A}\abs{Q_{\rphi}^{\star}(z,a)-Q_{\rphi}^{\star}(z',a)} \\
\le&
\max_{a\in A}\abs{\rphi(z,a)-\rphi(z',a)}
+
\gamma\spann\bigl(V_{\rphi}^{\star}\bigr),
\end{align*}
where the last step uses $
|\langle p-q, V_{\rphi}^{\star} \rangle|
\le
\frac{1}{2}\|p-q\|_1\operatorname{span}(V_{\rphi}^{\star})
 \leq \operatorname{span}(V_{\rphi}^{\star})$. Taking the maximum over
$z,z'$ gives:
\begin{align*}
(1-\gamma)\spann\bigl(V_{\rphi}^{\star}\bigr)
&\le
\max_{a\in A}\left(
\max_{z\in S_\phi}\rphi(z,a)-\min_{z\in S_\phi}\rphi(z,a)
\right) \\
&\le
\spann(\rphi),
\end{align*}
and hence:
\[
\spann\bigl(V_{\rphi}^{\star}\bigr)\le \frac{\spann(\rphi)}{1-\gamma}.
\]
Substituting this into \eqref{eq:policy-lifting-baseline-bound} yields \eqref{eq:policy-lifting-span-rphi}.
\end{proof}

After eliminating the $\spann\bigl(V_{\rphi}^{\star}\bigr)$ term from the upper bound, we can now compare the policy-lifting bound with those for reward lifting. Comparing Equation~\eqref{eq:policy-lifting-span-rphi} with Equation~\eqref{eq:benchmark-regret-via-D3} shows that reward lifting admits a tighter bound in the ideal case. Moreover, Equation~\eqref{eq:selector-regret-span-rphi} shows that, although our minimum-span reward heuristic for selecting a representative has a worse upper bound than policy lifting, it remains within a factor of two.


\section{Experiments}
\label{sec:experiments}

We now analyze the quantities and bounds studied in the paper through two experiments on synthetic MDPs.
Both experiments use $50$ randomly generated Garnet MDPs \cite{archibald1995generation} with $|S|=200$ concrete states, $|A|=4$ actions, branch factor $50$, discount factor $\gamma=0.9$, and rewards in $[0,1]$. For each MDP, we construct a model-irrelevance abstraction,  with thresholds $\epsilon_R=0.4$ and $\epsilon_P=1.4$, resulting in $30$ to $38$ abstract states.


For representative-dependent reward-lifting quantities, we evaluate the canonical representative $\bar r=r_\phi$, the minimum-span representative from Corollary~\ref{cor:min-reward-span-selector}, and $50$ random representatives of the form $\bar r=r_\phi+\Phib \bar u$ with $\bar u_i \stackrel{\mathrm{iid}}{\sim} \mathrm{Unif}[-1,1]$. Then, each quantity is computed for all sampled representatives and averaged. For each quantity, we compare the empirical, realized values and the upper bounds discussed in this paper.


\begin{table}[t]
\centering
\small
\begin{tabular}{lcc}
\toprule
Quantity & Value & Upper Bound\\
\midrule
$\epsilon_R$ & $0.399 \pm 0.001$ & --- \\
$\epsilon_P$ & $1.321 \pm 0.036$ & --- \\
$\Done$ & $0.245 \pm 0.009$ & $0.399 \pm 0.001$ \\
$\Dthree$ & $0.177 \pm 0.004$ & $0.399 \pm 0.001$ \\
$\Dtwo$ ($\rphi$) & $0.195 \pm 0.005$ & $0.399 \pm 0.001$ \\
$\Dtwo$ ($\bar r_{\min}$) & $0.201 \pm 0.006$ & $0.980 \pm 0.111$ \\
$\Dtwo$ (random) & $0.306 \pm 0.005$ & $2.905 \pm 0.098$ \\
\bottomrule
\end{tabular}
\caption{An empirical comparison of distances and bounds computed in Section~\ref{sec:reward-distance-geometry}.
Entries are mean $\pm$ standard deviation over $50$ sampled MDPs.
The bound column reports the matching computed upper bound from Section~\ref{sec:reward-distance-geometry}.}
\label{tab:exp1-planted-summary}
\vspace{-0.5cm}
\end{table}


Our first experiment validates the analysis in Section~\ref{sec:reward-distance-geometry}; the results are summarized in Table~\ref{tab:exp1-planted-summary}. Comparing the empirical values with their upper bounds shows that the bounds are nontrivial, and a per-sample check confirms that they are always valid, i.e., always larger than the realized quantity.

Moreover, the table indicates that $\bar r_{\min}$ from Corollary~\ref{cor:min-reward-span-selector} is a reasonable alternative to $\rphi$: its empirical performance is similar, although its bound is looser. We also note that, while $\rphi$ yields the tightest displayed bound and its bound matches the best bound available for $D_3$, it is not always the best choice of representative $\bar r$, as the empirical value of $D_3$ is smaller than $D_2(\rphi)$.

Next, we evaluate the suboptimality guarantees from Sections~\ref{sec:reward-lifting-regret} and~\ref{sec:policy-lifting-baseline}. For each of the $50$ sampled MDPs, we solve the MaxEnt RL problem on the concrete MDP under the true reward and under the lifted rewards induced by the representatives from Section~\ref{sec:reward-distance-geometry}. We compare four deployment rules: canonical reward lifting, $\hat r=\lift(r_\phi)$; the minimum-span selector from Corollary~\ref{cor:min-reward-span-selector}; the mean suboptimality over $50$ randomly sampled feasible representatives; and the direct policy-lifting baseline $\pil$ from \eqref{eq:pl-baseline}. For each reward-lifting rule, we compute the MaxEnt-optimal policy on the concrete MDP under the corresponding lifted reward and then evaluate that policy under the true reward. For the policy-lifting baseline, we directly deploy the lifted expert policy under the true reward. We measure suboptimality in all cases by comparing the resulting value function with the optimal value function under the true reward.

For reward lifting, the actual suboptimality is the quantity from Equation~\eqref{eq:general-reward-lifting-regret}; alongside it, we report the $\Dtwo$-based bound from Theorem~\ref{thm:arbitrary-regret-via-D2} with the realized value of $D_2$ and its upper bound from Equation~\eqref{eq:D2-upper-main}. For policy lifting, we report the actual suboptimality and the bound from Theorem~\ref{thm:policy-lifting-baseline}. Finally, in the last column, we provide the comparable bounds based on $\spann(\rphi)$ reported in Corollaries 
\ref{cor:span-u-from-rbar}, \ref{cor:selector-regret-span-rphi}, and
\ref{cor:policy-lifting-span-rphi} for lifting $\rphi$, $\bar r_{\min}$, and the policy, respectively.




\begin{table}[t]
\centering
\small 
\setlength{\tabcolsep}{3pt} 
\begin{tabular}{l c c c c}
\toprule
\textbf{Method} & {\makecell[c]{Actual\\Subopt.}} & {\makecell[c]{$D_2$-based\\Bound}} & {\makecell[c]{Span-based\\Bound}} & {\makecell[c]{$\text{span}(\phi)$\\Bound}} \\
\midrule
Lift $(\phi)$           & 0.065 \scalebox{.7}{$\pm$ .003} & 3.903 \scalebox{.7}{$\pm$ .10} & 7.989 \scalebox{.7}{$\pm$ .01} & 7.989 \scalebox{.7}{$\pm$ .01} \\
\addlinespace[2pt]
Lift $(\bar{r}_{\min})$ & 0.068 \scalebox{.7}{$\pm$ .004} & 4.011 \scalebox{.7}{$\pm$ .13} & 19.59 \scalebox{.7}{$\pm$ 2.2} & 234.5 \scalebox{.7}{$\pm$ 9.8} \\
\addlinespace[2pt]
Lift random $\bar{r}$   & 0.092 \scalebox{.7}{$\pm$ .003} & 4.830 \scalebox{.7}{$\pm$ .08} & 30.40 \scalebox{.7}{$\pm$ .69} & \multicolumn{1}{c}{---} \\
\addlinespace[2pt]
Lift policy             & 0.067 \scalebox{.7}{$\pm$ .003} & \multicolumn{1}{c}{---}        & 15.08 \scalebox{.7}{$\pm$ .91} & 121.3 \scalebox{.7}{$\pm$ 4.9} \\
\bottomrule
\end{tabular}
\caption{Suboptimality and upper bounds. Mean $\pm$ standard deviation over sampled MDPs.}
\label{tab:exp2-planted-summary}
\vspace{-5mm}
\end{table}

Table~\ref{tab:exp2-planted-summary} shows that the actual suboptimalities of the non-random methods are tightly clustered, even though their displayed upper bounds differ substantially. Canonical reward lifting attains the smallest mean suboptimality, but only by a negligible margin: its mean suboptimality is $0.065$, compared with $0.068$ for the minimum-span selector and $0.067$ for policy lifting. By contrast, the random-selector mean is higher, at $0.092$, which underscores the importance of selecting a good representative from the abstract feasible set. Moreover, since $\rphi$ is not recoverable in general and policy lifting does not yield a reward function, the practical value of $\bar r_{\min}$ is highlighted by its comparable suboptimality. We repeated the experiments over several $(\epsilon_R,\epsilon_P)$ settings, ranging from $(0.4,1.4)$ to $(0.6,1.65)$, and observed the same qualitative trends. We omit the detailed results due to space limitations.

\section{Conclusion}
In this paper, we studied inverse reinforcement learning under state abstractions, where demonstrations are available only at the abstract level while the goal is to recover rewards and plan in the concrete MDP. We introduced several distance notions to quantify the approximation error induced by reward lifting, showed how these distances reveal different geometric aspects of the problem, and derived explicit bounds in terms of abstraction quality. We then translated these reward-space guarantees into performance bounds for planning with lifted rewards, and compared them with a policy-lifting baseline through a maximum-entropy analogue of classical abstraction results. Together, these results provide a first step toward a principled understanding of how state abstraction affects reward recovery and downstream decision-making in IRL.
\bibliographystyle{IEEEtran}

\bibliography{sections/references}

@inproceedings{haarnoja2017reinforcement,
  title={Reinforcement learning with deep energy-based policies},
  author={Haarnoja, Tuomas and Tang, Haoran and Abbeel, Pieter and Levine, Sergey},
  booktitle={ICML},
  pages={1352--1361},
  year={2017},
}

@inproceedings{tercan2025relation,
  title={On the relation of bisimulation, model irrelevance, and corresponding regret bounds},
  author={Tercan, Alperen and Ozay, Necmiye},
  booktitle={NeurIPS 2025 Workshop: ARLET},
  year={2025}
}

@book{puterman2014markov,
  title={Markov decision processes: discrete stochastic dynamic programming},
  author={Puterman, Martin L},
  year={2014},
  publisher={John Wiley \& Sons}
}

@book{boyd2004convex,
  title={Convex optimization},
  author={Boyd, Stephen and Vandenberghe, Lieven},
  year={2004},
  publisher={Cambridge university press}
}

@article{cao2021identifiability,
  title={Identifiability in inverse reinforcement learning},
  author={Cao, Haoyang and Cohen, Samuel and Szpruch, Lukasz},
  journal={NeurIPS},
  volume={34},
  pages={12362--12373},
  year={2021}
}

@inproceedings{geist2019theory,
  title={A theory of regularized markov decision processes},
  author={Geist, Matthieu and Scherrer, Bruno and Pietquin, Olivier},
  booktitle={ICML},
  pages={2160--2169},
  year={2019},
}

@misc{jiang2018notes,
  title={Notes on state abstractions},
  author={Jiang, Nan},
  year={2018}
}

@inproceedings{shehab2024learning,
  title={Learning true objectives: Linear algebraic characterizations of identifiability in inverse reinforcement learning},
  author={Shehab, Mohamad Louai and Aspeel, Antoine and Ar{\'e}chiga, Nikos and Best, Andrew and Ozay, Necmiye},
  booktitle={L4DC},
  pages={1266--1277},
  year={2024},
}

@inproceedings{ng2000algorithms,
  title={Algorithms for inverse reinforcement learning.},
  author={Ng, Andrew Y and Russell, Stuart and others},
  booktitle={Icml},
  volume={1},
  number={2},
  pages={2},
  year={2000}
}

@inproceedings{ng1999policy,
  title={Policy invariance under reward transformations: Theory and application to reward shaping},
  author={Ng, Andrew Y and Harada, Daishi and Russell, Stuart},
  booktitle={Icml},
  volume={99},
  pages={278--287},
  year={1999},
  organization={Citeseer}
}

@article{archibald1995generation,
  author  = {T. W. Archibald and K. I. M. McKinnon and L. C. Thomas},
  title   = {On the Generation of Markov Decision Processes},
  journal = {Journal of the Operational Research Society},
  volume  = {46},
  number  = {3},
  pages   = {354--361},
  year    = {1995}
}

@inproceedings{ferns2004metrics,
  author    = {Norm Ferns and Prakash Panangaden and Doina Precup},
  title     = {Metrics for Finite Markov Decision Processes},
  booktitle = {AAAI},
  year      = {2004}
}

@inproceedings{skalse2023invariance,
  author    = {Joar Max Viktor Skalse and Matthew Farrugia-Roberts and Stuart Russell and Alessandro Abate and Adam Gleave},
  title     = {Invariance in Policy Optimisation and Partial Identifiability in Reward Learning},
  booktitle = {ICML},
  volume    = {202},
  pages     = {32033--32058},
  year      = {2023}
}

@inproceedings{shehab2025efficient,
  title={Efficient Reward Identification In Max Entropy Reinforcement Learning with Sparsity and Rank Priors},
  author={Shehab, Mohamad Louai and Tercan, Alperen and Ozay, Necmiye},
  booktitle={CDC},
  pages={5104--5111},
  year={2025},
  organization={IEEE}
}

@inproceedings{kim2021reward,
  title={Reward identification in inverse reinforcement learning},
  author={Kim, Kuno and Garg, Shivam and Shiragur, Kirankumar and Ermon, Stefano},
  booktitle={ICML},
  pages={5496--5505},
  year={2021},
}

@article{li2006towards,
  title={Towards a unified theory of state abstraction for MDPs.},
  author={Li, Lihong and Walsh, Thomas J and Littman, Michael L},
  journal={AI\&M},
  volume={1},
  number={2},
  pages={3},
  year={2006}
}

@article{krishnan2016hirl,
  title={HIRL: Hierarchical Inverse Reinforcement Learning for Long-Horizon Tasks with Delayed Rewards},
  author={Krishnan, Sanjay and others},
  journal={arXiv preprint arXiv:1604.06508},
  year={2016}
}

@article{hwang2022option,
  title={Option Compatible Reward Inverse Reinforcement Learning},
  author={Hwang, Rakhoon and Lee, Hanjin and Hwang, Hyung Ju},
  journal={Pattern Recognition Letters},
  volume={156},
  pages={16--22},
  year={2022},
  publisher={Elsevier}
}

@inproceedings{zhou2022srmirl,
  title={A Hierarchical Bayesian Approach to Inverse Reinforcement Learning with Symbolic Reward Machines},
  author={Zhou, Weichao and Li, Wenchao},
  booktitle={ICML},
  pages={26814--26839},
  year={2022},
}

@inproceedings{kumar2023graphirl,
  title={Graph Inverse Reinforcement Learning from Diverse Videos},
  author={Kumar, Sateesh and Zamir, A. R. and Gupta, Abhinav and Pinto, Lerrel},
  booktitle={CoRL},
  pages={55--66},
  year={2023},
}

\end{document}